\AddToHook{package/hyperref/before}{\RequirePackage{float}}
\documentclass[a4paper,fleqn]{cas-dc}
\usepackage[numbers]{natbib}
\usepackage{booktabs,tabularx,array}
\usepackage{amsmath,amssymb}
\usepackage{algorithm,enumitem}
\usepackage{xurl}
\ExplSyntaxOn
\keys_set:nn { stm / mktitle } { nologo=true }
\cs_set_eq:NN \kbs_original_printorcid \printorcid
\RenewDocumentCommand \printorcid {} {\seq_if_empty:NF \g_stm_orcid_seq {\kbs_original_printorcid}}
\ExplSyntaxOff
\makeatletter
\ifdefined\Gread@transgrouptrue
 \patchcmd{\Gread@pdf}{\Gread@transgrouptrue}{\Gread@transgroupfalse}
 {}{\PackageError{kbs-layout}{PDF group compatibility patch failed}{Check pdftex.def before compiling.}}
\fi
\renewcommand\floatc@ruled[2]{{\sffamily\fontsize{9}{11}\selectfont{\bfseries #1} #2\par}}
\patchcmd{\@BAlancecol}{\setbox\@leftcolumn}
 {\typeout{KBS-BALANCE split-depth=\the\dp1}\advance\@tempdima by\dp1\setbox\@leftcolumn}
 {}{\PackageError{kbs-layout}{Final-page balance compatibility patch failed}{Check balance.sty before compiling.}}
\makeatother
\hypersetup{pdftitle={TarCoNet: Target-conditioned contextual competition for surgical action triplet segmentation},pdfauthor={Yanchong Xue; Wanting Zhang; Lingtao Yu; Guochao Zhang},pdfsubject={Surgical action triplet segmentation}}
\AtBeginDocument{%
 \typeout{KBS-PROBE textwidth=\the\textwidth; textheight=\the\textheight; columnwidth=\the\columnwidth; columnsep=\the\columnsep}%
 \typeout{KBS-PROBE baseline=\the\baselineskip; parindent=\the\parindent; parskip=\the\parskip}%
 \typeout{KBS-PROBE floatsep=\the\floatsep; textfloatsep=\the\textfloatsep; intextsep=\the\intextsep; dblfloatsep=\the\dblfloatsep; dbltextfloatsep=\the\dbltextfloatsep}%
 \typeout{KBS-PROBE abovedisplayskip=\the\abovedisplayskip; belowdisplayskip=\the\belowdisplayskip; mathindent=\the\mathindent}%
}

\begin{document}
\shorttitle{TarCoNet}
\shortauthors{Xue et al.}
\title[mode=title]{TarCoNet: Target-conditioned contextual competition for surgical action triplet segmentation}
\author[1]{Yanchong Xue}
\ead{thouofsgs@hrbeu.edu.cn}
\author[1]{Wanting Zhang}
\ead{zhangwt@hrbeu.edu.cn}
\author[1]{Lingtao Yu}
\cormark[1]
\ead{yulingtaohrbeu@163.com}
\author[2]{Guochao Zhang}
\ead{m18689856730@163.com}
\affiliation[1]{organization={College of Mechanical and Electrical Engineering, Harbin Engineering University},
 addressline={No. 145 Nantong Street, Nangang District},city={Harbin},postcode={150001},state={Heilongjiang Province},country={P. R. China}}
\affiliation[2]{organization={Department of Thoracic Surgery I, Hainan Cancer Hospital},
 addressline={No. 6 Changbin West 4th Street, Xiuying District},city={Haikou},postcode={570312},state={Hainan Province},country={P. R. China}}
\cortext[1]{Corresponding author.}
\begin{abstract}
Surgical action triplet segmentation assigns each instrument instance a mask and an instrument-verb-target (IVT) label. When similar instruments act on different targets within the same frame, their joint labels depend on context specific to each instance. We introduce TarCoNet, a target-conditioned competition network that preserves each instrument query's aggregate reliability-weighted target disagreement and redistributes it across competitors according to their reliability. Disagreement is computed from predicted target distributions, with foreground and non-null target probabilities providing the reliability weights. The reallocated weights combine competitors' attention maps into a spatial density that discounts contextual attention before renormalization, refining the final semantic representation from a single red-green-blue (RGB) frame. On ten CholecTriplet-Seg evaluation videos, TarCoNet improves pooled average precision (AP) for complete mask-IVT prediction by 1.59 and 0.80 points over a common-protocol Mask2Former-Triplet (M2F-Triplet) implementation under two training seeds. The same second-seed model gains 1.58 AP points over M2F-Triplet on eight additional videos from the dataset. Controlled comparisons support the proposed combination of target-conditioned query strength and reliability-based spatial allocation for instance-level semantic refinement.
\end{abstract}
\begin{keywords}
Surgical action triplets \sep Instance segmentation \sep Context modeling \sep Query competition \sep Target-conditioned attention
\end{keywords}
\maketitle

\section{Introduction}\label{sec:1}

Understanding a surgical scene requires associating each action with the instrument performing it and the target being acted upon \cite{ref01,ref02}. Surgical action triplets express this relationship as an instrument-verb-target (IVT) label \cite{ref03,ref04,ref05}. Spatial grounding adds the location of the responsible instrument to this semantic description. CholecTriplet-Seg provides instrument instance masks linked to triplet labels, establishing surgical action triplet segmentation as a joint localization and recognition task \cite{ref06}. The resulting predictions describe individual interactions within a frame, including scenes in which several instruments are active simultaneously.

\begin{figure}[pos=tbp]
\centering
\includegraphics{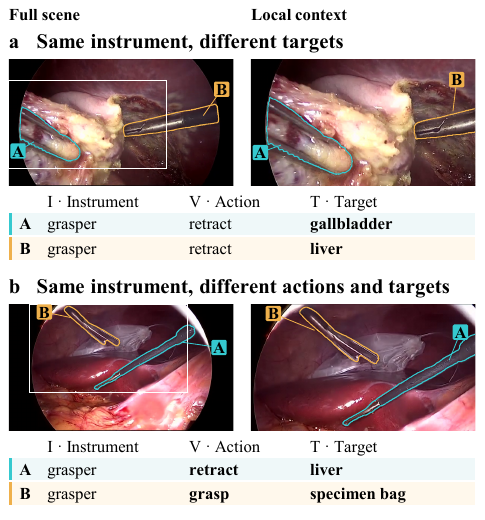}
\caption{Instance-specific action and target labels in surgical scenes. Examples from CholecTriplet-Seg \cite{ref06} show (a) two graspers retracting different targets and (b) two graspers performing different actions on different targets. Cyan and amber contours delineate ground-truth instrument masks for instances A and B; the rows give their instrument (I), verb (V), and target (T) labels. The right column enlarges the regions outlined in white in the corresponding full scenes. Both examples are drawn from the training videos.}
\label{fig:1}
\end{figure}

The examples in Fig.~\ref{fig:1} show the semantic distinctions between instruments of the same type. In Fig.~\ref{fig:1}(a), two graspers both retract tissue, but their targets are the gallbladder and the liver. In Fig.~\ref{fig:1}(b), one grasper retracts the liver while another grasps a specimen bag. Surrounding image regions provide evidence about these differences, including the object near the instrument tip and its relation to the instrument \cite{ref03}. Such cases motivate a context model that adapts to the action and target associated with each instrument instance.

Contextual attention can be guided by different descriptions of an interaction \cite{ref07,ref08,ref09,ref10}. In human-object interaction detection, the Instance-Centric Attention Network (iCAN) selects context using the appearance of individual human and object instances \cite{ref11}. Rendezvous uses instrument-category activations to guide verb and target recognition, and semantic attention to associate triplet components \cite{ref03}. For triplet segmentation, TargetFusionNet fuses weak anatomical priors from a pretrained model with instrument instance queries \cite{ref06}. We focus on the relationships among the target predictions already available for the instrument instances in a frame.

Mask2Former represents candidate instances through learned query vectors and uses predicted masks to constrain spatial feature aggregation \cite{ref12}. Query predictions can also organize interactions across instances \cite{ref13,ref14,ref15}. In 3D instance segmentation, CompetitorFormer models competition using predicted mask overlap and confidence-derived rankings, incorporating these relations into query features and attention \cite{ref16}. For surgical triplet segmentation, the relevant design choice is how differences between predicted targets should influence the context read by each instrument query.

A target-dependent weight for each query pair can change both the total competition assigned to a query and the contribution of each competitor to its spatial distribution. These choices play different roles: the total determines how strongly context is modulated, whereas the mixture of competitor attention maps determines where that modulation acts. This motivates retaining the aggregate target relation to set query-wise competition while using foreground and non-null target probabilities to determine the mixture of competitors' spatial attention maps.

We propose the Target-conditioned Competition Network (TarCoNet) to implement this allocation. For each query pair, differences between predicted target distributions are weighted by the foreground and non-null target probabilities of both queries. TarCoNet preserves the total relation weight for each query and redistributes it over competitors in proportion to their reliability. Their spatial attention maps then form a competition density that discounts the current query's contextual attention before renormalization. The resulting context refines the semantic representation at the final decoder layer. All conditioning signals come from the network's own predictions for the current red-green-blue (RGB) frame.

On CholecTriplet-Seg, TarCoNet improves complete mask-IVT average precision (AP) over common-protocol baselines under two training seeds. This metric requires both correct instrument localization and a correct joint label. Paired comparisons with a direct pairwise allocation rule test reliability-based redistribution in both seed conditions. A second-seed control compares target-conditioned query-wise strength with image-level calibration, and the TarCoNet model from that seed is evaluated on eight additional videos. Our contributions are:

\begin{enumerate}[label=(\arabic*),leftmargin=1.8em,itemsep=2pt,topsep=3pt,parsep=0pt]

\item A target-conditioned contextual competition rule that preserves each query's aggregate relation weight and reallocates it through competitor reliability, producing a spatial density for final semantic refinement.

\item \begingroup\emergencystretch=10pt A controlled evaluation of complete instance-level triplet prediction that distinguishes full-network gains from the effects of spatial allocation and competition strength, with paired comparisons under two training seeds and additional-video evaluation.\par\endgroup

\end{enumerate}

\section{Related Work}\label{sec:2}

\subsection{Instance-grounded surgical action understanding}\label{sec:2.1}

Surgical triplet recognition models both the components of an interaction and their association \cite{ref17,ref18,ref19,ref20}. TripNet uses instrument activation maps to guide verb and target recognition, then learns their association in a three-dimensional interaction space \cite{ref21}. Rendezvous replaces this association mechanism with mixed self- and cross-attention and introduces CholecT50, a benchmark of 50 videos with 100 triplet classes \cite{ref03}. Rendezvous in time extends this framework by fusing current and past features through attention, particularly for verb recognition \cite{ref22}. These methods use frame-level triplet labels; detection and segmentation formulations add spatially explicit predictions for individual instrument instances \cite{ref06,ref23,ref24}.

Spatial grounding assigns each interaction to a particular instrument instance \cite{ref06,ref25}. Sharma et al. introduce the Multi-Class Instrument-aware Transformer--Interaction Graph (MCIT-IG) for triplet detection \cite{ref25}. It associates a triplet with each detected instrument box through target embeddings and an interaction graph. CholecTriplet-Seg links triplet annotations to instrument instance masks, supporting pixel-level localization together with joint IVT prediction \cite{ref06}. Its Mask2Former-Triplet (M2F-Triplet) baseline predicts a mask and one joint triplet class for each query. TarCoNet adopts this segmentation task and studies context allocation for refining instance-level semantic predictions.

\subsection{Context and target-aware fusion}\label{sec:2.2}

Context models differ in how they condition spatial feature aggregation \cite{ref26,ref27,ref28}. In human-object interaction detection, iCAN uses human and object appearance to attend to contextual regions across the image \cite{ref11}. Rendezvous uses instrument-category activations to guide channel attention for verbs and spatial attention for targets \cite{ref03}. MCIT-IG introduces target-class embeddings conditioned on instrument and image features \cite{ref25}. Its bipartite graph connects instrument instances to target classes, with edge features used to predict verbs. The conditioning information thus ranges from instance appearance to category activations and learned target representations.

TargetFusionNet brings anatomical context into triplet segmentation through a separate source of target information \cite{ref06}. It encodes tissue logits from a pretrained EndoViT model into multiscale anatomical features, which serve as auxiliary memory for instrument queries. Gated cross-attention injects this memory into the decoder layers, controlling how much anatomical information enters the query representation. TarCoNet uses the current queries' target distributions and foreground and non-null probabilities to regulate context attention.

\subsection{Query competition and conditional allocation}\label{sec:2.3}

The Detection Transformer (DETR) formulates detection as set prediction with learned object queries and bipartite matching \cite{ref29}. Mask2Former uses predicted masks to restrict each query's cross-attention to spatial features \cite{ref12}. CompetitorFormer derives competitive relationships from earlier mask overlaps and confidence rankings in 3D instance segmentation \cite{ref16}. It encodes these relationships in query representations and self-attention biases. Its rank cross-attention separately uses query-relative similarity scores to reweight spatial attention.

TarCoNet preserves each query's aggregate relation weight from reliability-weighted target disagreement and redistributes it over competitors in proportion to their reliability. The reallocated weights mix competitors' spatial attention maps into a competition density. This density discounts the receiving query's context attention before renormalization and final semantic refinement.

\section{Method}\label{sec:3}

\subsection{Task formulation and overview of TarCoNet}\label{sec:3.1}

Given one RGB frame, surgical action triplet segmentation predicts instrument instance masks with associated joint IVT labels \cite{ref06}. The label vocabulary comprises six instrument classes, ten verbs and fifteen targets, with 100 valid joint combinations \cite{ref03,ref06}. The target vocabulary includes a null label, while foreground supervision identifies queries assigned to instrument instances.

\begin{figure*}[pos=tbp]
\centering
\includegraphics{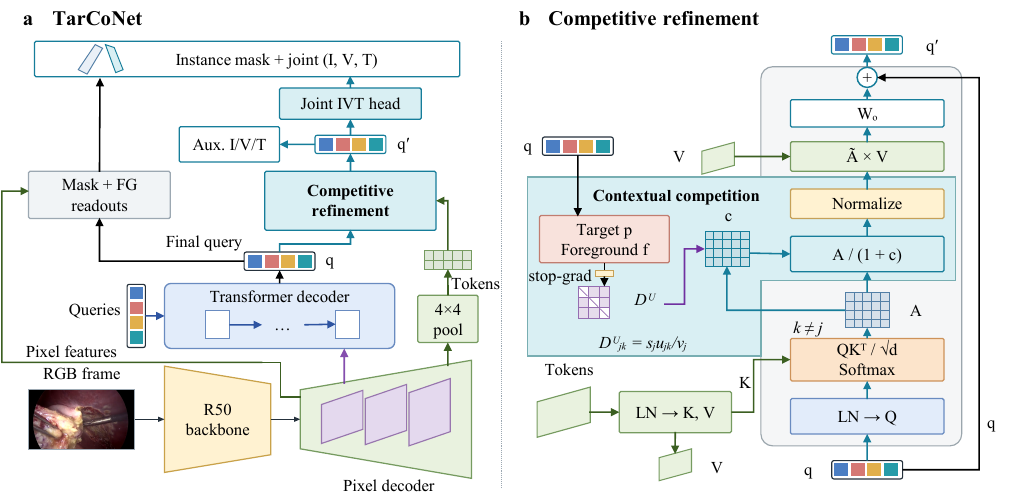}
\caption{Overview of TarCoNet. (a) The backbone and pixel decoder supply visual features to the query decoder. Final query \(q\) enters competitive refinement; the original mask and foreground readouts combine with the refined joint-IVT prediction. (b) Current target and foreground predictions define the competition-weight matrix \({D}^{\mathrm{U}}\) through a stop-gradient branch. Competitor attention maps form a density that discounts context attention before normalization, value aggregation and residual refinement. Queries and values are 256-dimensional; projected queries and keys are 64-dimensional. The 4-by-4 label specifies the pooling kernel and stride. Colored query blocks depict representations schematically. FG, foreground; LN, layer normalization.}
\label{fig:2}
\end{figure*}

Fig.~\ref{fig:2} shows the architecture. A ResNet-50 backbone \cite{ref30} and Mask2Former pixel decoder provide visual features to a transformer decoder with \(N=100\) queries \cite{ref12}. Each query represents a candidate instrument instance. The initial prediction and nine decoder blocks produce ten supervised prediction levels. Each query has a foreground score, a 100-way joint head and auxiliary instrument, verb and target heads. Contextual competition is applied once, at the final level. It reads the original query predictions, constructs a spatial competition density and uses the resulting context to update the final semantic representation.

Let \({q}_{j}\) denote the original final query and \({q'}_{j}\) its refined representation, both of dimension 256. The original query supplies the mask and foreground readouts. The joint and component heads read \({q'}_{j}\) for the final semantic outputs. The target head also reads \({q}_{j}\) to supply the conditioning distribution, using the same parameters for both readouts.

\subsection{Instance-conditioned context reading}\label{sec:3.2}

The context branch reads the stride-4 pixel-decoder features. We pool them with a 4-by-4 kernel and stride, weighting each cell by its valid image area. This produces a stride-16 context grid whose partially valid cells average over their valid area. Flattening the grid gives spatial tokens \({z}_{x}\) over the valid domain \(\Omega \), with \(n=\left| \Omega \right| \). Padding cells are excluded from attention. Indices \(x\) and \(y\) identify spatial tokens.

Separate layer normalizations \cite{ref31} with epsilon \({10}^{-5}\) are applied to the queries and tokens. Learned linear maps \({W}_{Q}\), \({W}_{K}\) and \({W}_{V}\) yield \({Q}_{j}\), \({K}_{x}\) and \({V}_{x}\), with 64-dimensional queries and keys and 256-dimensional values. All projections are bias-free, and the context branch uses zero dropout. For each receiving query, the attention logit and its normalized spatial weight are \cite{ref32}

\begin{equation}
\label{eq:1}
\begin{aligned}
{e}_{j}\left( x\right) &=\frac{{{Q}_{j}}^{\top }{K}_{x}}{\sqrt{64}}, \\{A}_{j}\left( x\right) &=\frac{\operatorname{exp} \left( {e}_{j}\left( x\right) \right) }{\sum_{y\in \Omega }{\operatorname{exp} \left( {e}_{j}\left( y\right) \right) }}
\end{aligned}
\end{equation}

The normalization runs over spatial tokens for each query. Consequently, each competitor also has an attention map \({A}_{k}\left( x\right) \) on the same domain. These maps supply the spatial distributions used by the competition rule; the values \({V}_{x}\) remain the features aggregated for semantic refinement.

\subsection{Target-conditioned strength and reliability-based allocation}\label{sec:3.3}

Competition is conditioned on the original final predictions. Let \({f}_{j}\) be the foreground probability obtained by a sigmoid, and let \({p}_{j}\) be the target softmax distribution, whose null entry gives the null-class probability. We weight a query by its foreground and non-null probabilities:

\begin{equation}
\label{eq:2}
\begin{aligned}
{r}_{j}&={f}_{j}\left( 1-{p}_{j,\mathrm{null}}\right) , \\{u}_{jk}&=\mathbb{1}\left[ j\ne k\right] {r}_{j}{r}_{k}
\end{aligned}
\end{equation}

Here, \({r}_{j}\) is the query reliability weight and \({u}_{jk}\) excludes self-pairs. Sums over \(k\) run over the \(N\) queries. Low foreground probability or high null probability reduces the query's contribution to competition. To compare target predictions, we use their fourteen non-null entries \({p}_{j}^{+}\):

\begin{equation}
\label{eq:3}
{\delta }_{jk}=1-\operatorname{clip} \left( \frac{\left\langle {p}_{j}^{+},{p}_{k}^{+}\right\rangle }{\operatorname{max} \left( {\left\lVert {p}_{j}^{+}\right\rVert }_{2}{\left\lVert {p}_{k}^{+}\right\rVert }_{2},{10}^{-6}\right) },0,1\right) 
\end{equation}

The clipped cosine measures agreement between the directions of the target distributions, and \({\delta }_{jk}\) measures their disagreement. It uses the full non-null distribution, retaining differences beyond the highest-scoring target class. The norm floor stabilizes pairs with very small non-null probabilities.

The target relation and reliability totals for query \(j\) are

\begin{equation}
\label{eq:4}
\begin{aligned}
{s}_{j}&=\sum_{k}{{u}_{jk}{\delta }_{jk}}, \\{v}_{j}&=\sum_{k}{{u}_{jk}}
\end{aligned}
\end{equation}

A direct pairwise rule would use \({u}_{jk}{\delta }_{jk}\) to weight each competitor. Such weights determine both the total assigned to the receiving query and the competitors' relative contributions to the spatial mixture. We retain the total target relation and allocate it according to reliability:

\begin{equation}
\label{eq:5}
{D}_{jk}^{\mathrm{U}}=\left\{ \begin{array}{ll}\frac{{s}_{j}{u}_{jk}}{{v}_{j}} & \text{if }{v}_{j}>0, \\ 0 & \text{if }{v}_{j}=0.\end{array}\right. 
\end{equation}

This rule satisfies \(\sum_{k}{{D}_{jk}^{\mathrm{U}}}={s}_{j}\). For \({v}_{j}>0\), the factor \({r}_{j}\) cancels from the relative allocation, so the mixture weights are proportional to the competitors' \({r}_{k}\). Target disagreement still determines the row total through \({s}_{j}\). The superscript \(\mathrm{U}\) denotes this allocation rule within TarCoNet.

\begin{figure}[pos=tbp]
\centering
\includegraphics{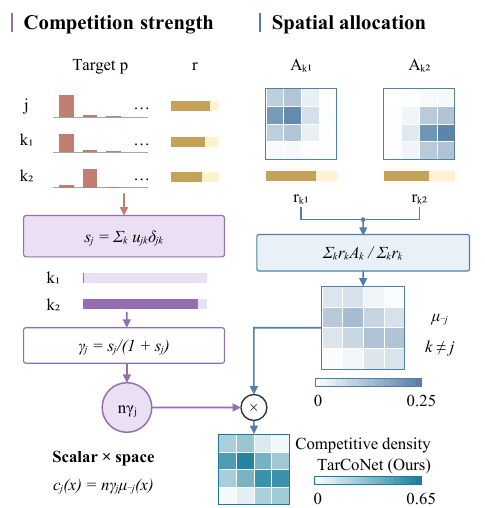}
\caption{Construction of competition strength and spatial allocation. Target disagreement weighted by reliability determines the total relation weight and bounded strength \({\gamma }_{j}\). Competitor attention maps are mixed according to reliability to obtain \({\mu }_{-j}\). Their product with the valid-token count gives the competition density. This algebraic example contains one receiving query, two competitors and sixteen spatial tokens; TarCoNet uses 100 queries and a variable number of valid tokens. Attention maps and their mixture share the blue scale, while density uses the separate teal scale.}
\label{fig:3}
\end{figure}

Fig.~\ref{fig:3} shows the two quantities that describe the resulting density. We define a bounded strength \({\gamma }_{j}\) and a reliability-weighted spatial mixture \({\mu }_{-j}\left( x\right) \):

\begin{equation}
\label{eq:6}
\begin{aligned}
{\gamma }_{j}&=\frac{{s}_{j}}{1+{s}_{j}}, \\{\mu }_{-j}\left( x\right) &=\frac{\sum_{k\ne j}{{r}_{k}{A}_{k}\left( x\right) }}{\sum_{k\ne j}{{r}_{k}}}
\end{aligned}
\end{equation}

The mixture is zero when its denominator is zero. The strength depends on target disagreement, reliability and the current query set. At fixed reliability and attention maps, target disagreement affects the aggregate weight, while the spatial mixture is determined by the competing attention maps and their reliability.

\subsection{Competitive refinement and design properties}\label{sec:3.4}

The reallocated weights produce a density over the context domain:

\begin{equation}
\label{eq:7}
{c}_{j}\left( x\right) =\frac{n\sum_{k}{{D}_{jk}^{\mathrm{U}}{A}_{k}\left( x\right) }}{1+\sum_{k}{{D}_{jk}^{\mathrm{U}}}}=n{\gamma }_{j}{\mu }_{-j}\left( x\right) 
\end{equation}

The equality follows from the preserved row total and the reliability-based allocation. We use this density to discount the receiving query's attention, with remaining mass \({Z}_{j}\) and renormalized weights \({\widetilde{A}}_{j}\left( x\right) \):

\begin{equation}
\label{eq:8}
\begin{aligned}
{Z}_{j}&=\sum_{y\in \Omega }{\frac{{A}_{j}\left( y\right) }{1+{c}_{j}\left( y\right) }}, \\{\widetilde{A}}_{j}\left( x\right) &=\frac{\frac{{A}_{j}\left( x\right) }{1+{c}_{j}\left( x\right) }}{{Z}_{j}}
\end{aligned}
\end{equation}

The revised attention aggregates the spatial values and updates the query through the learned output projection \({W}_{o}\):

\begin{equation}
\label{eq:9}
{q'}_{j}={q}_{j}+{W}_{o}\sum_{x\in \Omega }{{\widetilde{A}}_{j}\left( x\right) {V}_{x}}
\end{equation}

Competitor queries contribute their attention distributions to the density; the aggregated features are \({V}_{x}\) from the image tokens. The residual output \({q'}_{j}\) then feeds the final semantic heads shown in Fig.~\ref{fig:2}.

Two algebraic properties clarify how the refinement acts. For a nonempty valid domain with normalized attention maps,

\begin{equation}
\label{eq:10}
\frac{1}{n}\sum_{x\in \Omega }{{c}_{j}\left( x\right) }={\gamma }_{j}.
\end{equation}

Thus, \({\gamma }_{j}\) specifies the average density and \({\mu }_{-j}\) specifies its spatial distribution. The normalized update can also be written directly in terms of the original attention logits:

\begin{equation}
\label{eq:11}
{\widetilde{A}}_{j}\left( x\right) ={\operatorname{softmax}}_{x\in \Omega } \left( {e}_{j}\left( x\right) -\operatorname{log} \left( 1+{c}_{j}\left( x\right) \right) \right) .
\end{equation}

\begin{figure}[pos=tbp]
\centering
\includegraphics{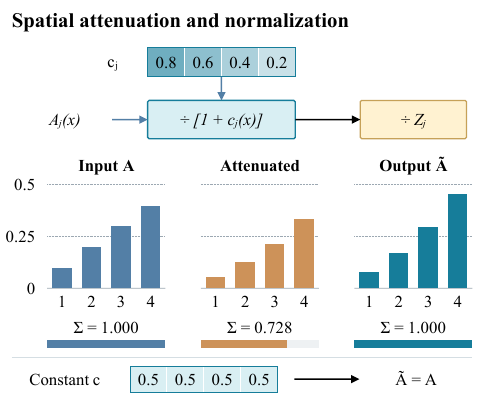}
\caption{Spatial attenuation followed by normalization. A four-token arithmetic example applies density values (0.8, 0.6, 0.4, 0.2) to initial attention (0.1, 0.2, 0.3, 0.4). Division by one plus the density yields total mass \({Z}_{j}\) of approximately 0.728; normalization restores unit mass and changes the relative weights. The lower example shows that a constant density of 0.5 preserves the initial distribution after normalization. These panels illustrate the computation using prescribed values.}
\label{fig:4}
\end{figure}

The term subtracted from each logit depends on the local competition density. For two positions with positive initial attention, their weight ratio is multiplied by \(\frac{1+{c}_{j}\left( y\right) }{1+{c}_{j}\left( x\right) }\). Higher density therefore reduces a position's weight relative to a lower-density position. A spatially constant density cancels during renormalization. Fig.~\ref{fig:4} illustrates this relative reweighting and the constant-density case using a four-token arithmetic example.

\subsection{Learning and inference}\label{sec:3.5}

Each image and prediction level uses Hungarian matching between queries and ground-truth instances \cite{ref29}. The classification matching cost is the negative product of foreground probability and the conditional joint probability of the ground-truth triplet, weighted by 2. Mask binary cross-entropy and Dice costs each have weight 5. The resulting assignment is shared by foreground, joint, component and mask losses at that level. Earlier levels use their original predictions; the final level uses the refined semantic predictions with the original mask and foreground readouts.

At each image and prediction level, mask matching costs use 12,544 uniformly sampled coordinates shared by all predicted and ground-truth masks. Mask losses use 12,544 points per matched pair. We select the 9,408 most uncertain points from 37,632 uniformly sampled candidates, defining uncertainty as the negative absolute mask logit \cite{ref33}. The remaining 3,136 points are sampled afresh. Predicted logits and target values are bilinearly sampled, and Dice adds 1 to both its numerator and denominator.

For image \(i\), let \({m}_{i}\) be the number of annotated instances and \({d}_{i}={m}_{i}+0.1\left( N-{m}_{i}\right) \). Foreground binary cross-entropy assigns weight 1 to matched queries and 0.1 to unmatched queries, then divides by \({d}_{i}\). Joint and component cross-entropies are summed over matched queries and divided by the same denominator. The semantic objective is

\begin{equation}
\label{eq:12}
\begin{aligned}
{\mathcal{L}}_{\mathrm{sem}}&={\mathcal{L}}_{\mathrm{100}}+0.5\kappa \left( {\mathcal{L}}_{\mathrm{I}}+{\mathcal{L}}_{\mathrm{V}}+{\mathcal{L}}_{\mathrm{T}}\right) , \\\kappa &=\frac{\operatorname{ln} \left( 100\right) }{\operatorname{ln} \left( 900\right) }.
\end{aligned}
\end{equation}

Here, \({\mathcal{L}}_{\mathrm{100}}\) denotes the joint-class cross-entropy, and \({\mathcal{L}}_{\mathrm{I}}\), \({\mathcal{L}}_{\mathrm{V}}\) and \({\mathcal{L}}_{\mathrm{T}}\) denote the auxiliary instrument, verb and target cross-entropies. The fixed scale \(\kappa \) uses the Cartesian class count \(6\times 10\times 15=900\). Mask binary cross-entropy and Dice losses are averaged over the matched instances within each image, with zero contribution for an empty match set. For a batch of \(B\) images, the total objective sums all ten prediction levels before averaging over images:

\begin{equation}
\label{eq:13}
\begin{aligned}
\mathcal{L}&=\frac{1}{B}\sum_{i=1}^{B}\sum_{\ell =0}^{9}\bigl[ 2{\mathcal{L}}_{\mathrm{FG},i}^{\left( \ell \right) }+2{\mathcal{L}}_{\mathrm{sem},i}^{\left( \ell \right) }\\ &\qquad +5{\mathcal{L}}_{\mathrm{mask},i}^{\left( \ell \right) }+5{\mathcal{L}}_{\mathrm{dice},i}^{\left( \ell \right) }\bigr].
\end{aligned}
\end{equation}

In Eq.~\eqref{eq:13}, \(\ell =0\) denotes the initial prediction and \(\ell =1,\ldots ,9\) the decoder outputs; \({\mathcal{L}}_{\mathrm{FG}}\), \({\mathcal{L}}_{\mathrm{mask}}\) and \({\mathcal{L}}_{\mathrm{dice}}\) denote foreground binary cross-entropy, mask binary cross-entropy and Dice losses, respectively. The conditioning probabilities and relation weights are computed in 32-bit floating-point precision (FP32) with stopped gradients. Gradients remain active through the attention maps, including those contributed by competitors, and through the context projections and residual output. Rows with zero reliability total yield zero competition. An empty token domain yields zero context, and a zero attention-normalization total returns a zero row.

The output projection \({W}_{o}\) is initialized to zero; the query, key and value projections use zero-mean normal initialization with standard deviation 0.02. Algorithm~\ref{alg:1} summarizes the final-level computation.

\begin{algorithm}[tbp]
\fontsize{9}{11}\selectfont
\sffamily
\caption{Contextual competition in TarCoNet.}
\label{alg:1}
\textbf{Input: }Final \(q\), pixel features, validity mask.\par
\begin{enumerate}[label=\arabic*.,leftmargin=1.7em,itemsep=1.5pt,topsep=3pt,parsep=0pt]
\item Pool features; obtain tokens and \(\Omega ,n\).
\item Read original \(f\) and \(p\) from \(q\).
\item Normalize and project to \(Q\), \(K\) and \(V\).
\item Compute spatial \(A\) using Eq.~\eqref{eq:1}.
\item Compute \(r\), \(u\), \(\delta \) using Eqs.~\eqref{eq:2}--\eqref{eq:3}.
\item Compute \(s\), \(v\), \({D}^{\mathrm{U}}\) using Eqs.~\eqref{eq:4}--\eqref{eq:5}.
\item Form density \(c\) using Eq.~\eqref{eq:7}.
\item Attenuate and normalize \(A\) using Eq.~\eqref{eq:8}.
\item Compute refined \(q'\) using Eq.~\eqref{eq:9}.
\item Read joint and auxiliary heads from \(q'\).
\end{enumerate}
\textbf{Output: }Refined semantics and original masks/FG.
\end{algorithm}

At inference, the original foreground probability is multiplied by each refined conditional joint-class probability. We select the top 100 query-class pairs from the resulting 100-by-100 score array, breaking ties by ascending query and class index. Mask logits are bilinearly resized to the padded canvas, cropped to the valid image extent and resized to the original resolution. Each selected score is then multiplied by mask quality, defined as the mean sigmoid mask probability over positive mask pixels at the original image resolution. Binary masks use a zero-logit threshold. Empty masks are removed without replacing the discarded candidates. The joint class specifies the complete IVT label for each retained mask. Final ordering follows the quality-adjusted score, with fixed prediction identifiers breaking ties.

For component evaluation, each query's foreground-weighted 100-class joint probabilities are marginalized over the corresponding instrument, verb or target labels. For each component, we select the highest-probability label and multiply its marginalized probability by the same mask quality.

\section{Experiments}\label{sec:4}

We evaluate TarCoNet on complete mask-IVT prediction and then compare the context-allocation rules that underlie its refinement. Additional-video evaluation and component- and video-level results show how the aggregate gains are distributed.

\subsection{Dataset and common protocol}\label{sec:4.1}

\begingroup Experiments used CholecTriplet-Seg \cite{ref06}, which associates instrument instance masks with surgical action trip\-lets. Table~\ref{tab:1} summarizes the three fixed video sets. Training retained frames with no annotated instances. The training and evaluation sets were disjoint at the video level for the current models. The ten-video main evaluation set (D10) had informed model development; the eight-video additional evaluation set (D8), from the same dataset, had also been used in earlier research.\par\endgroup

\begin{table*}[pos=tbp]
\caption{Video sets and common comparison protocol. Panel B distinguishes shared conditions from the learning definitions retained by each model.}
\label{tab:1}
\centering
\fontsize{9}{11}\selectfont
\setlength{\tabcolsep}{4.5pt}
\renewcommand{\arraystretch}{1.12}
\begin{tabularx}{\linewidth}{@{}p{12mm}p{12mm}p{17mm}p{23mm}>{\raggedright\arraybackslash}X@{}}
\toprule
\multicolumn{5}{@{}l@{}}{\textbf{A. Data and evaluation roles}} \\
\midrule
\textbf{Set} & \textbf{Videos} & \textbf{Frames} & \textbf{GT instances} & \textbf{Role} \\
\midrule
Train & 19 & 10,317 & 17,327 & Model fitting; empty frames retained \\
D10 & 10 & 5,843 & 9,685 & Main evaluation \\
D8 & 8 & 5,641 & 8,934 & Additional evaluation with final S16 weights \\
\bottomrule
\end{tabularx}
\par\smallskip
\begin{tabularx}{\linewidth}{@{}>{\raggedright\arraybackslash}p{25mm}>{\raggedright\arraybackslash}p{60mm}>{\raggedright\arraybackslash}X@{}}
\toprule
\multicolumn{3}{@{}l@{}}{\textbf{B. Common settings and model-specific learning}} \\
\midrule
\textbf{Item} & \textbf{Common setting} & \textbf{Model-specific definition} \\
\midrule
Input and network & Single RGB; long edge 640; ResNet-50/Mask2Former; 100 queries & Shared by all models \\
Training endpoint & 20 epochs; final weights; batch 8; AdamW & Shared budget; learning definitions below \\
Classification & 100 valid joint IVT classes; background weight 0.1 & M2F: joint 101-way softmax. C1/TarCoNet: separate foreground and conditional 100-way joint head. \\
Auxiliary heads & Joint mask-IVT supervision & M2F: none. C1/TarCoNet: instrument, verb and target heads, as in Eq.~\eqref{eq:12}. \\
Matching & Per-image, per-level Hungarian matching; class/mask/Dice weights 2/5/5 & M2F uses joint probabilities; C1/TarCoNet use foreground \ensuremath{\times} conditional joint probabilities. \\
Loss normalization & Ten supervised prediction levels & M2F: classification and mask denominators over the physical batch. C1/TarCoNet: per-image normalization, then batch mean. \\
Evaluation & Same complete mask-IVT readout and metrics & Component AP derived from the main joint predictions \\
\bottomrule
\end{tabularx}
\par\smallskip
\raggedright M2F denotes the common-protocol M2F-Triplet implementation; C1 is the internal baseline. All context variants inherit the C1/TarCoNet learning formulation. S16 denotes training seed 20260916. GT, ground-truth instances.
\end{table*}

\begingroup\emergencystretch=10pt The training videos were VID01, VID02, VID04, VID05, VID06, VID12, VID27, VID31, VID32, VID36, VID40, VID43, VID47, VID52, VID57, VID60, VID62, VID73 and VID79. D10 comprised VID08, VID10, VID13, VID23, VID26, VID35, VID74, VID78, VID96 and VID103. D8 comprised VID14, VID15, VID22, VID49, VID50, VID51, VID65 and VID66.\par\endgroup

\begingroup All models used a ResNet-50 backbone and Mask2\-Former architecture \cite{ref12} with 100 queries. RGB frames were resized proportionally to a 640-pixel long edge, scaled to [0, 1] and normalized with ImageNet channel means (0.485, 0.456, 0.406) and standard deviations (0.229, 0.224, 0.225), and padded on the right and bottom to multiples of 32. Images used bilinear interpolation and ground-truth masks used nearest-neighbor interpolation. Training applied horizontal flipping with probability 0.5, determined by the seed, epoch and frame identifier. The backbone used ImageNet pretraining \cite{ref34}; the remaining shared parameters came from a common untrained state.\par\endgroup

We trained for 20 epochs with batch size 8, retaining the final batch of five images, for 25,800 optimizer updates. AdamW \cite{ref35} used a learning rate of \({10}^{-4}\), a backbone learning-rate multiplier of 0.1 and weight decay of 0.05, with zero decay for normalization and embedding parameters. After 500 warm-up updates, a cosine schedule \cite{ref36} reduced the learning rate to 0.01 times its base value. Evaluation used the final-epoch weights with batch size 1. Runs used automatic mixed precision with 16-bit floating-point (FP16) operations \cite{ref37}, with the loss scale capped at 16 and TensorFloat-32 (TF32) disabled, on an NVIDIA GeForce RTX 5060 Ti. The software environment comprised PyTorch 2.7.1 \cite{ref38} with CUDA 12.8 and Transformers 4.57.1 \cite{ref39}.

M2F-Triplet is our common-protocol implementation of the joint mask-and-triplet baseline in \cite{ref06}. C1 is an internal baseline with the same foreground, joint and auxiliary semantic heads and learning objective as TarCoNet. Their classification and loss-normalization definitions are given in Table~\ref{tab:1}. The M2F comparison evaluates the complete method, while the C1-based variants compare contextual refinement within a shared learning formulation.

\begingroup\emergencystretch=10pt The two training seeds were 20260915 (S15) and 20260916 (S16). Both seeds reused the same initial state for shared parameters; variant-specific initialization and data randomness varied with the seed. TarCoNet's S15 results informed exploratory candidate selection; the S16 confirmation run evaluated the rule after it was fixed. All reported differences pair models with the same seed and evaluation set. D8 evaluation reused the final S16 weights.\par\endgroup

The primary metric was complete mask-IVT AP following the Common Objects in Context (COCO) evaluation convention \cite{ref40}, averaged over mask intersection-over-union (IoU) thresholds from 0.50 to 0.95 in steps of 0.05. A match required both a correct joint IVT label and sufficient mask overlap. AP50 and AP75 denote AP at IoU thresholds of 0.50 and 0.75; AR100 is average recall with up to 100 predictions per image. Scores are expressed on a 0--100 scale and differences in AP points. Models shared the candidate selection, mask restoration, quality scoring and component marginalization described in Section~\ref{sec:3.5}. Pooled metrics were computed jointly over all frames in each evaluation set; video-level AP was computed separately for each video.

\subsection{Main comparison}\label{sec:4.2}

TarCoNet achieved complete mask-IVT AP of 13.53 under S15 and 12.99 under S16 on D10 (Table~\ref{tab:2}). These results improved on M2F-Triplet by 1.59 and 0.80 AP points, respectively. AP50 and AP75 also increased under both seeds. Against C1, which shares TarCoNet's semantic learning formulation, the AP gains were 0.64 and 1.04 points.

\begin{table}[pos=tbp]
\caption{Complete mask-IVT results on D10.}
\label{tab:2}
\centering
\fontsize{9}{11}\selectfont
\setlength{\tabcolsep}{4.5pt}
\renewcommand{\arraystretch}{1.12}
\begin{tabularx}{\linewidth}{@{}>{\raggedright\arraybackslash}Xrrrr@{}}
\toprule
\textbf{Method} & \textbf{AP \ensuremath{\uparrow}} & \textbf{AP}\textbf{\textsubscript{50}}\textbf{ \ensuremath{\uparrow}} & \textbf{AP}\textbf{\textsubscript{75}}\textbf{ \ensuremath{\uparrow}} & \textbf{AR}\textbf{\textsubscript{100}}\textbf{ \ensuremath{\uparrow}} \\
\midrule
\multicolumn{5}{@{}l@{}}{\textbf{S15 (seed 20260915)}} \\
M2F & 11.94 & 15.65 & 13.49 & \textbf{55.76} \\
C1 & 12.89 & 17.07 & 14.65 & 50.61 \\
\textbf{TarCoNet (Ours)} & \textbf{13.53} & \textbf{17.74} & \textbf{15.26} & 54.18 \\
\multicolumn{5}{@{}l@{}}{\textbf{S16 (seed 20260916)}} \\
\midrule
M2F & 12.19 & 16.10 & 13.64 & \textbf{53.81} \\
C1 & 11.95 & 15.90 & 13.40 & 52.82 \\
\textbf{TarCoNet (Ours)} & \textbf{12.99} & \textbf{16.95} & \textbf{14.61} & 52.53 \\
\bottomrule
\end{tabularx}
\par\smallskip
\raggedright All metrics are on a 0--100 scale; higher is better. Bold values mark the best result within each seed. M2F and C1 are defined in Table~\ref{tab:1}.
\end{table}

TarCoNet's AR100 was 1.58 points lower than M2F-Triplet under S15 and 1.28 points lower under S16.

\subsection{Controlled comparison of context allocation}\label{sec:4.3}

We used C1 as the starting point for three controlled variants. Plain context (B) adds the same pooled context branch as TarCoNet and aggregates values using the original attention \({A}_{j}\left( x\right) \). Pairwise allocation (M) and graph-level calibrated allocation (G) retain the competitive refinement pathway but change its weights. The graph in G comprises the queries within one image. All variants use the same semantic heads and loss formulation. U denotes TarCoNet's allocation rule, defined in Eq.~\eqref{eq:5}.

M assigns each competitor its reliability-weighted target disagreement:

\begin{equation}
\label{eq:14}
{D}_{jk}^{\mathrm{M}}={u}_{jk}{\delta }_{jk}.
\end{equation}

For a common prediction state, M and U have the same row total \({s}_{j}\) and strength \({\gamma }_{j}\). Their spatial weighting rules differ: M retains pairwise target disagreement in the relative competitor weights, while U allocates the row total according to reliability. This comparison tests the value of that redistribution.

G retains the reliability-weighted spatial mixture and changes how strength is assigned across receiving queries. Using \({v}_{j}\) and \({\gamma }_{j}\) from Section~\ref{sec:3}, we define

\begin{equation}
\label{eq:15}
\begin{aligned}
{h}_{j}&=\frac{{v}_{j}}{1+{v}_{j}}, \\\alpha &=\frac{\sum_{j}{{\gamma }_{j}}}{\sum_{j}{{h}_{j}}}, \\{\beta }_{j}&=\alpha {h}_{j}, \\{t}_{j}&=\frac{{\beta }_{j}}{1-{\beta }_{j}},
\end{aligned}
\end{equation}

and set

\begin{equation}
\label{eq:16}
{D}_{jk}^{\mathrm{G}}=\left\{ \begin{array}{ll}\frac{{t}_{j}{u}_{jk}}{{v}_{j}} & \text{if }{v}_{j}>0, \\ 0 & \text{if }{v}_{j}=0.\end{array}\right. 
\end{equation}

\begin{figure}[pos=tbp]
\centering
\includegraphics{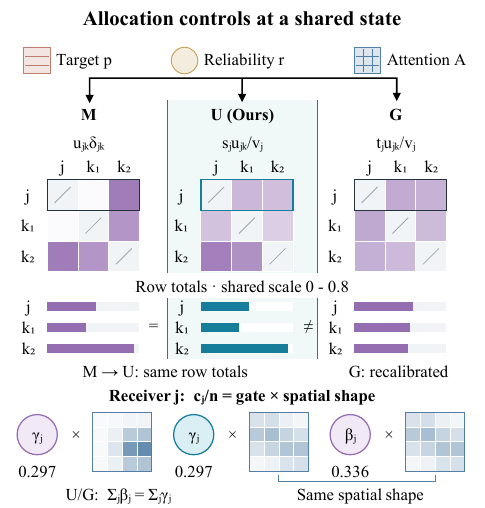}
\caption{Allocation controls evaluated on one illustrative state with three queries and sixteen spatial tokens. Rows receive competition from columns; self-pairs are excluded. Pairwise allocation (M) and TarCoNet (U, Ours) share row totals and strength, while U and the graph-level calibrated rule (G) share the reliability-weighted spatial mixture. The lower panels factor \(\frac{{c}_{j}}{n}\) into a gate and spatial shape. G uses \({h}_{j}=\frac{{v}_{j}}{1+{v}_{j}}\), \(\alpha =\frac{\sum_{j}{{\gamma }_{j}}}{\sum_{j}{{h}_{j}}}\), \({\beta }_{j}=\alpha {h}_{j}\) and \({t}_{j}=\frac{{\beta }_{j}}{1-{\beta }_{j}}\), preserving the sum of effective gates across the image. Matrix weights and spatial mixtures use separate shared color scales.}
\label{fig:5}
\end{figure}

Here, \({h}_{j}\) is a bounded transform of the reliability total, \(\alpha \) is the shared image-level scale, \({\beta }_{j}\) is the calibrated strength, and \({t}_{j}\) is the row total that realizes it. When \(\sum_{j}{{h}_{j}}=0\), \(\alpha \) is set to zero. G yields density \({c}_{j}^{\mathrm{G}}\left( x\right) =n{\beta }_{j}{\mu }_{-j}\left( x\right) \) and satisfies \(\sum_{j}{{\beta }_{j}}=\sum_{j}{{\gamma }_{j}}\). Thus, it retains target information through the image-level coefficient \(\alpha \) and assigns each query a strength proportional to \({h}_{j}\). TarCoNet instead retains the query-specific target-conditioned strength \({\gamma }_{j}\). Fig.~\ref{fig:5} shows these relationships on a shared illustrative state. The equalities describe the rules at that state; each variant was trained end to end under the common protocol.

\begingroup\emergencystretch=10pt The B/U comparison in Table~\ref{tab:3} tests prediction-conditioned spatial reweighting within the same context architecture. Under S15, plain context B obtained 12.02 AP, compared with 12.89 for C1. TarCoNet reached 13.53 AP, gaining 1.52 points over B.\par\endgroup

\begin{table}[pos=tbp]
\caption{Complete mask-IVT results for context and allocation controls on D10.}
\label{tab:3}
\centering
\fontsize{9}{11}\selectfont
\setlength{\tabcolsep}{4.5pt}
\renewcommand{\arraystretch}{1.12}
\begin{tabularx}{\linewidth}{@{}>{\raggedright\arraybackslash}Xrrrr@{}}
\toprule
\textbf{Method} & \textbf{AP \ensuremath{\uparrow}} & \textbf{AP}\textbf{\textsubscript{50}}\textbf{ \ensuremath{\uparrow}} & \textbf{AP}\textbf{\textsubscript{75}}\textbf{ \ensuremath{\uparrow}} & \textbf{AR}\textbf{\textsubscript{100}}\textbf{ \ensuremath{\uparrow}} \\
\midrule
\multicolumn{5}{@{}l@{}}{\textbf{S15 (seed 20260915)}} \\
C1 & 12.89 & 17.07 & 14.65 & 50.61 \\
B & 12.02 & 16.08 & 13.34 & 51.71 \\
M & 13.22 & 17.19 & 14.92 & 52.31 \\
\textbf{TarCoNet (Ours)} & \textbf{13.53} & \textbf{17.74} & \textbf{15.26} & \textbf{54.18} \\
\multicolumn{5}{@{}l@{}}{\textbf{S16 (seed 20260916)}} \\
\midrule
C1 & 11.95 & 15.90 & 13.40 & 52.82 \\
M & 12.53 & 16.57 & 14.20 & 52.39 \\
G & 12.48 & 16.32 & 13.96 & \textbf{54.68} \\
\textbf{TarCoNet (Ours)} & \textbf{12.99} & \textbf{16.95} & \textbf{14.61} & 52.53 \\
\bottomrule
\end{tabularx}
\par\smallskip
\raggedright Bold values mark the best result within each seed. B: plain context; M: pairwise allocation; G: graph-level calibrated allocation. TarCoNet uses U.
\end{table}

TarCoNet exceeded M by 0.31 AP points under S15 and 0.46 under S16. Both comparisons favored reliability-based allocation of the target-conditioned row total. AP50 and AP75 followed the same direction, supporting this choice across overlap thresholds.

\begin{figure}[pos=tbp]
\centering
\includegraphics{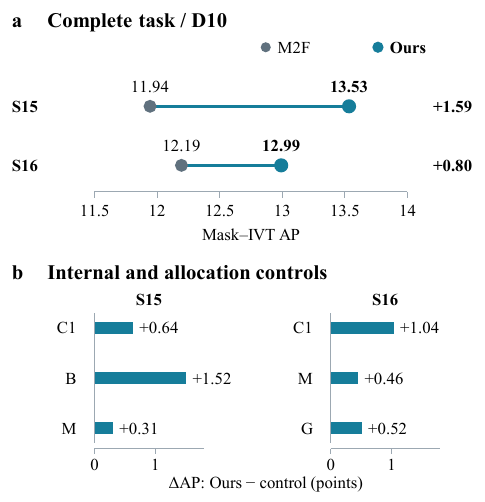}
\caption{D10 pooled mask-IVT AP comparisons. (a) Lines connect M2F and TarCoNet endpoints within each seed. (b) Bars show TarCoNet minus each completed control, using the same horizontal scale across seeds. S15 and S16 denote seeds 20260915 and 20260916. Ours denotes TarCoNet; M2F denotes the common-protocol M2F-Triplet implementation. The plotted endpoints are those reported in Tables~\ref{tab:2} and \ref{tab:3}.}
\label{fig:6}
\end{figure}

Under S16, TarCoNet achieved 12.99 AP against 12.48 for G, a gain of 0.52 points. AR100 was 52.53 for TarCoNet and 54.68 for G. The AP comparison supports TarCoNet's query-wise strength rule alongside a control that retains target information in the image-level calibration. Fig.~\ref{fig:6} summarizes the same-seed method comparisons and the gains over the corresponding controls.

\subsection{Evaluation on additional videos}\label{sec:4.4}

Using the unchanged S16 weights, TarCoNet achieved 10.67 complete mask-IVT AP on D8 (Table~\ref{tab:4}), improving on M2F-Triplet and C1 by 1.58 and 1.63 points. AP50 and AP75 also increased. The pooled AP advantage extended to the eight-video additional evaluation set. AR100 was 50.82 for TarCoNet, compared with 56.03 for M2F-Triplet and 55.08 for C1.

\begin{table}[pos=tbp]
\caption{Complete mask-IVT evaluation on D8 with final S16 weights.}
\label{tab:4}
\centering
\fontsize{9}{11}\selectfont
\setlength{\tabcolsep}{4.5pt}
\renewcommand{\arraystretch}{1.12}
\begin{tabularx}{\linewidth}{@{}>{\raggedright\arraybackslash}Xrrrr@{}}
\toprule
\textbf{Method} & \textbf{AP \ensuremath{\uparrow}} & \textbf{AP}\textbf{\textsubscript{50}}\textbf{ \ensuremath{\uparrow}} & \textbf{AP}\textbf{\textsubscript{75}}\textbf{ \ensuremath{\uparrow}} & \textbf{AR}\textbf{\textsubscript{100}}\textbf{ \ensuremath{\uparrow}} \\
\midrule
M2F & 9.09 & 12.40 & 10.10 & \textbf{56.03} \\
C1 & 9.04 & 12.47 & 10.11 & 55.08 \\
\textbf{TarCoNet (Ours)} & \textbf{10.67} & \textbf{14.49} & \textbf{12.00} & 50.82 \\
\bottomrule
\end{tabularx}
\par\smallskip
\raggedright Bold values mark the best result. The S16 checkpoints are reused on eight additional videos from the same dataset. All metrics are on a 0--100 scale.
\end{table}

\begin{figure}[pos=tbp]
\centering
\includegraphics{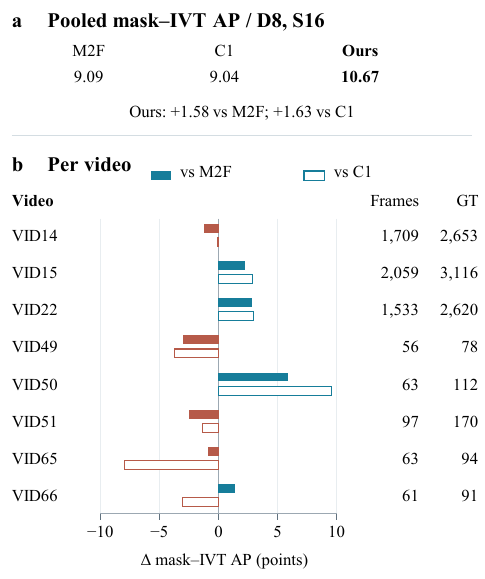}
\caption{Pooled and video-level results on D8 using the final S16 weights. (a) Pooled mask-IVT AP and TarCoNet's gains over M2F and C1. (b) All eight videos, with AP differences relative to M2F (filled bars) and C1 (outlined bars). Frames and GT give image and annotated-instance counts. Positive and negative values share a common axis. Pooled AP is computed jointly over all frames; video-level AP is computed separately for each video. Ours denotes TarCoNet.}
\label{fig:7}
\end{figure}

Fig.~\ref{fig:7} relates the pooled result to all eight videos. Video-level AP differences had mixed signs, and video sizes varied substantially: VID14, VID15 and VID22 accounted for 5,301 of the 5,641 frames (93.97\%). Against C1, the unweighted mean of the eight video-level AP differences was \ensuremath{-}0.0894 points, while the pooled gain was +1.6347 points. Pooled AP ranks predictions jointly across the evaluation frames; the video macro-average gives each video equal weight.

\subsection{Component and video-level analysis}\label{sec:4.5}

\begin{figure}[pos=tbp]
\centering
\includegraphics{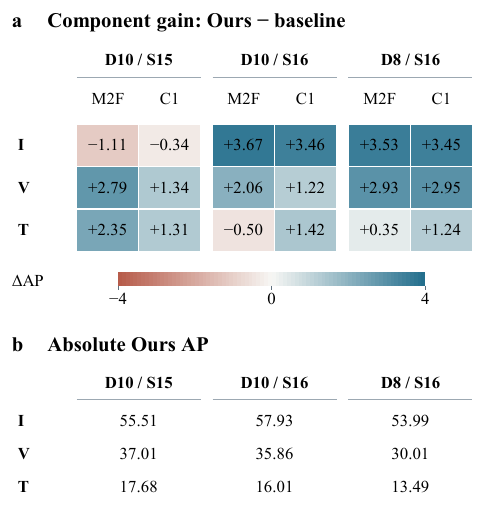}
\caption{Component mask AP derived from joint predictions. (a) TarCoNet minus M2F or C1 in AP points for instrument (I), verb (V) and target (T), grouped by evaluation set and seed. The eighteen differences share a zero-centered color scale. (b) TarCoNet's absolute component AP for each condition. Component probabilities are obtained by marginalizing the joint triplet probabilities as described in Section~\ref{sec:3.5}. Ours denotes TarCoNet.}
\label{fig:8}
\end{figure}

Fig.~\ref{fig:8} compares instrument, verb and target mask AP derived from the joint predictions using the marginalization in Section~\ref{sec:3.5}. Relative to C1, verb and target AP increased under both D10 seeds. Instrument AP was lower under S15 and higher under S16. Relative to M2F-Triplet, instrument AP decreased under S15 and target AP decreased under S16. The joint-task gains thus coexisted with component-specific changes. On D8, all three components had higher AP than both baselines.

\begin{figure*}[pos=tbp]
\centering
\includegraphics{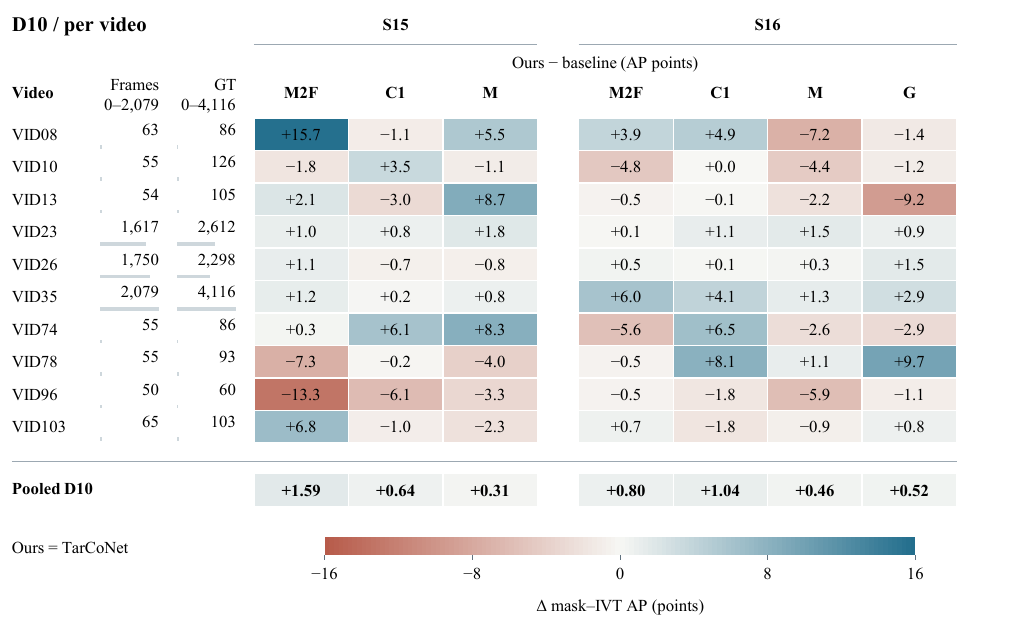}
\caption{Video-level mask-IVT AP differences on D10. Every cell shows TarCoNet minus the column's baseline in AP points, with S15 and S16 comparisons grouped separately. All ten videos appear in numerical order; Frames and GT report image and instance counts. The seventy video-level differences use one color scale and one-decimal labels. The separate Pooled D10 row contains the seven differences in pooled AP computed over all D10 frames, shown to two decimals. Count bars have their own labeled scales. Ours denotes TarCoNet.}
\label{fig:9}
\end{figure*}

The complete D10 video-level results in Fig.~\ref{fig:9} show how the pooled comparisons span individual videos. Gains varied in sign across the ten videos under both training seeds. For S16 versus M2F-Triplet, the unweighted video mean was \ensuremath{-}0.0708 AP points and the pooled gain was +0.7967.

\subsection{Computational characteristics}\label{sec:4.6}

C1 contained 44,036,484 parameters; TarCoNet, M and G each contained 44,201,348. The context branch therefore added 164,864 parameters, approximately 0.165 million, to C1. Recorded training times were approximately 11.4 and 11.2 hours for TarCoNet under S15 and S16, respectively, and 6.3 hours for each M2F-Triplet run. These times cover the respective training workflows, including their task heads and loss implementations. TarCoNet used the same single-frame RGB input and instrument-mask/IVT annotations as C1; its target conditioning was computed from the network's current predictions.

\section{Discussion}\label{sec:5}

The controlled comparisons support a specific organization of prediction-conditioned context: reliability-weighted target disagreement determines each query's aggregate competition, and competitor reliability determines the relative mixture of spatial attention maps. The plain-context comparison supports conditioned reweighting within the added context branch. The M/U and G/U comparisons then address the mixture and the receiving-query strength, respectively (Table~\ref{tab:3}). At a common prediction state, M and U preserve the same mean competition density while using different competitor-weighting rules; U and G share the reliability-based spatial mixture but use different query-wise strength rules. A spatially uniform density cancels during attention renormalization (Section~\ref{sec:3.4}), so competition changes relative attention weights through spatial differences in the density. At a fixed nonuniform mixture, increasing query strength increases the relative penalty on locations with higher mixture density.

The target head links supervised semantic learning to context formation by supplying the target distributions used to construct competition weights. TargetFusionNet incorporates target information through weak anatomical memory and gated query fusion \cite{ref06}. TarCoNet constructs its density from current query predictions and competitors' attention maps, forming the condition within the task network. CompetitorFormer uses mask-overlap and confidence-rank relations to regulate query features and self-attention \cite{ref16}; TarCoNet aggregates target disagreement and redistributes the resulting competition weight for final semantic refinement.

The pooled AP gains on D10 and D8 describe improved complete instrument-interaction prediction under the common protocol, with distinct recall and component profiles. A correct joint detection pairs the IVT label with sufficient mask overlap, whereas component evaluation uses probabilities marginalized across compatible joint classes. At the video level, the mixed directions of change show why the aggregate task score should be read together with performance across individual surgical sequences (Fig.~\ref{fig:7} and Fig.~\ref{fig:9}).

A focused next step is to study how strength and spatial allocation respond when predicted target relations become uncertain. Foreground and non-null probabilities enter both computations, linking strength and mixing through shared conditioning inputs. Controlled changes to target distributions at a fixed attention state would clarify the sensitivity of each rule; corresponding task evaluations would connect that sensitivity to joint AP. Applying the same comparisons to another query-based interaction task would test whether the allocation rule remains beneficial with a different target vocabulary and instance composition.

\section{Conclusion}\label{sec:6}

We introduced TarCoNet for surgical action triplet segmentation, using predictions from the current RGB frame to condition the contextual readout of instrument queries. It preserves each query's aggregate reliability-weighted target disagreement and reallocates that total according to competitor reliability. The resulting density discounts contextual attention before renormalization and a residual update to the final semantic representation. Under a common training and evaluation protocol, the network improved complete mask-IVT AP over M2F-Triplet and the internal C1 baseline in both seed conditions. The allocation controls supported its reliability-based spatial mixture and query-wise strength assignment, and the same second-seed model retained a pooled AP advantage on eight additional videos of the same dataset. These findings support assigning predicted target relations and competitor reliability distinct roles in contextual refinement.

\section*{CRediT authorship contribution statement}
Yanchong Xue: Conceptualization, Methodology, Software, Validation, Formal analysis, Investigation, Data curation, Visualization, Writing -- original draft. Wanting Zhang: Investigation, Validation. Lingtao Yu: Supervision, Resources. Guochao Zhang: Investigation, Resources.

\section*{Funding}
The authors received no specific funding for this work.

\section*{Declaration of competing interest}
The authors declare no conflict of interest.

\section*{Data availability}
The CholecTriplet-Seg dataset used in this study is available through Synapse (\url{https://doi.org/10.7303/syn70783776.1}). The aggregate results supporting the reported comparisons are presented in the figures and tables of this article.

\section*{Code availability}
The code supporting this study are being prepared for public release at \url{https://github.com/thouofsgs/TarCoNet}

\section*{Declaration of generative AI and AI-assisted technologies in the manuscript preparation process}
During the preparation of this work, the authors used ChatGPT (OpenAI) to assist with language editing and improve the readability of the manuscript. The authors reviewed and edited the resulting content as needed and take full responsibility for the content of the article.

\section*{Acknowledgements}
The authors have no acknowledgments to declare.


\begin{thebibliography}{40}
\bibitem{ref01}
Y. Ban, J.A. Eckhoff, T.M. Ward, D.A. Hashimoto, O.R. Meireles, D. Rus, G. Rosman, Concept Graph Neural Networks for Surgical Video Understanding, IEEE Trans. Med. Imaging 43 (1) (2024) 264--274. \url{https://doi.org/10.1109/tmi.2023.3299518}.
\bibitem{ref02}
S. Zhao, Y. Liu, Q. Wang, D. Sun, R. Liu, S.K. Zhou, MURPHY: improving surgical workflow analysis with large-scale datasets and relation-aware models, npj Digit. Surg. 1 (1) (2026) 14. \url{https://doi.org/10.1038/s44484-026-00011-9}.
\bibitem{ref03}
C.I. Nwoye, T. Yu, C. Gonzalez, B. Seeliger, P. Mascagni, D. Mutter, J. Marescaux, N. Padoy, Rendezvous: Attention mechanisms for the recognition of surgical action triplets in endoscopic videos, Med. Image Anal. 78 (2022) 102433. \url{https://doi.org/10.1016/j.media.2022.102433}.
\bibitem{ref04}
C.I. Nwoye, D. Alapatt, T. Yu, A. Vardazaryan, F. Xia, Z. Zhao, T. Xia, F. Jia, Y. Yang, H. Wang, D. Yu, G. Zheng, X. Duan, N. Getty, R. Sanchez-Matilla, M. Robu, L. Zhang, H. Chen, J. Wang, L. Wang, B. Zhang, B. Gerats, S. Raviteja, R. Sathish, R. Tao, S. Kondo, W. Pang, H. Ren, J.R. Abbing, M.H. Sarhan, S. Bodenstedt, N. Bhasker, B. Oliveira, H.R. Torres, L. Ling, F. Gaida, T. Czempiel, J.L. Vilaça, P. Morais, J. Fonseca, R.M. Egging, I.N. Wijma, C. Qian, G. Bian, Z. Li, V. Balasubramanian, D. Sheet, I. Luengo, Y. Zhu, S. Ding, J.-A. Aschenbrenner, N.E. van der Kar, M. Xu, M. Islam, L. Seenivasan, A. Jenke, D. Stoyanov, D. Mutter, P. Mascagni, B. Seeliger, C. Gonzalez, N. Padoy, CholecTriplet2021: A benchmark challenge for surgical action triplet recognition, Med. Image Anal. 86 (2023) 102803. \url{https://doi.org/10.1016/j.media.2023.102803}.
\bibitem{ref05}
Y. Jeon, J. Shin, S. Park, B. Kim, K. Park, N. Oh, K.-H. Jung, CurConMix: A Curriculum Contrastive Learning Framework for Enhancing Surgical Action Triplet Recognition, Medical Image Computing and Computer Assisted Intervention -- MICCAI 2025 (Lecture Notes in Computer Science) 15968 (2025) 149--158. \url{https://doi.org/10.1007/978-3-032-05114-1_15}.
\bibitem{ref06}
O. Alabi, M. Wei, C. Budd, T. Vercauteren, M. Shi, Grounding surgical action triplets with instrument instance segmentation: a dataset and target-aware fusion approach, Int. J. Comput. Assist. Radiol. Surg. 21 (5) (2026) 901--908. \url{https://doi.org/10.1007/s11548-026-03596-1}.
\bibitem{ref07}
M. Tamura, H. Ohashi, T. Yoshinaga, QPIC: Query-Based Pairwise Human-Object Interaction Detection with Image-Wide Contextual Information, 2021 IEEE/CVF Conference on Computer Vision and Pattern Recognition (CVPR) (2021) 10405--10414. \url{https://doi.org/10.1109/cvpr46437.2021.01027}.
\bibitem{ref08}
J. Park, J.-W. Park, J.-S. Lee, ViPLO: Vision Transformer Based Pose-Conditioned Self-Loop Graph for Human-Object Interaction Detection, 2023 IEEE/CVF Conference on Computer Vision and Pattern Recognition (CVPR) (2023) 17152--17162. \url{https://doi.org/10.1109/cvpr52729.2023.01645}.
\bibitem{ref09}
N. Xi, J. Meng, J. Yuan, Chain-of-Look Prompting for Verb-centric Surgical Triplet Recognition in Endoscopic Videos, Proceedings of the 31st ACM International Conference on Multimedia (2023) 5007--5016. \url{https://doi.org/10.1145/3581783.3611898}.
\bibitem{ref10}
P. Li, X. Shu, C.-M. Feng, Y. Feng, W. Zuo, J. Tang, Surgical video workflow analysis via visual-language learning, npj Health Syst. 2 (1) (2025) 5. \url{https://doi.org/10.1038/s44401-024-00010-3}.
\bibitem{ref11}
C. Gao, Y. Zou, J.-B. Huang, iCAN: Instance-Centric Attention Network for Human-Object Interaction Detection, Proceedings of the British Machine Vision Conference (BMVC) (2018). \url{https://bmvc2018.org/contents/papers/0017.pdf}.
\bibitem{ref12}
B. Cheng, I. Misra, A.G. Schwing, A. Kirillov, R. Girdhar, Masked-attention Mask Transformer for Universal Image Segmentation, Proceedings of the IEEE/CVF Conference on Computer Vision and Pattern Recognition (CVPR) (2022) 1280--1289. \url{https://doi.org/10.1109/cvpr52688.2022.00135}.
\bibitem{ref13}
Y. Gao, Y. Sun, X. Ding, C. Zhao, S. Liu, EASE-DETR: Easing the Competition among Object Queries, 2024 IEEE/CVF Conference on Computer Vision and Pattern Recognition (CVPR) (2024) 17282--17291. \url{https://doi.org/10.1109/cvpr52733.2024.01636}.
\bibitem{ref14}
X. Hou, M. Liu, S. Zhang, P. Wei, B. Chen, X. Lan, Relation DETR: Exploring Explicit Position Relation Prior for Object Detection, Computer Vision -- ECCV 2024 15108 (2025) 89--105. \url{https://doi.org/10.1007/978-3-031-72973-7_6}.
\bibitem{ref15}
B. Kim, J. Lee, J. Kang, E.-S. Kim, H.J. Kim, HOTR: End-to-End Human-Object Interaction Detection with Transformers, 2021 IEEE/CVF Conference on Computer Vision and Pattern Recognition (CVPR) (2021) 74--83. \url{https://doi.org/10.1109/cvpr46437.2021.00014}.
\bibitem{ref16}
D. Wang, J. Yang, H. Gong, J. Liu, D. Wang, CompetitorFormer: Mitigating Query Conflicts for 3D Instance Segmentation via Competitive Strategy, Proceedings of the IEEE/CVF Conference on Computer Vision and Pattern Recognition (CVPR) (2026) 34724--34733. \url{https://openaccess.thecvf.com/content/CVPR2026/html/Wang_CompetitorFormer_Mitigating_Query_Conflicts_for_3D_Instance_Segmentation_via_Competitive_CVPR_2026_paper.html}.
\bibitem{ref17}
Y. Chen, S. He, Y. Jin, J. Qin, Surgical Activity Triplet Recognition via Triplet Disentanglement, Medical Image Computing and Computer Assisted Intervention -- MICCAI 2023 (Lecture Notes in Computer Science) 14228 (2023) 451--461. \url{https://doi.org/10.1007/978-3-031-43996-4_43}.
\bibitem{ref18}
S. Gui, Z. Wang, J. Chen, X. Zhou, C. Zhang, Y. Cao, MT4MTL-KD: A Multi-Teacher Knowledge Distillation Framework for Triplet Recognition, IEEE Trans. Med. Imaging 43 (4) (2024) 1628--1639. \url{https://doi.org/10.1109/tmi.2023.3345736}.
\bibitem{ref19}
S. Gui, Z. Wang, Tail-Enhanced Representation Learning for Surgical Triplet Recognition, Medical Image Computing and Computer Assisted Intervention -- MICCAI 2024 (Lecture Notes in Computer Science) 15011 (2024) 689--699. \url{https://doi.org/10.1007/978-3-031-72120-5_64}.
\bibitem{ref20}
X. Zou, D. Yu, G. Zheng, Capturing action triplet correlations for accurate surgical activity recognition, Comput. Med. Imaging Graph. 124 (2025) 102604. \url{https://doi.org/10.1016/j.compmedimag.2025.102604}.
\bibitem{ref21}
C.I. Nwoye, C. Gonzalez, T. Yu, P. Mascagni, D. Mutter, J. Marescaux, N. Padoy, Recognition of Instrument-Tissue Interactions in Endoscopic Videos via Action Triplets, Medical Image Computing and Computer Assisted Intervention -- MICCAI 2020 12263 (2020) 364--374. \url{https://doi.org/10.1007/978-3-030-59716-0_35}.
\bibitem{ref22}
S. Sharma, C.I. Nwoye, D. Mutter, N. Padoy, Rendezvous in time: an attention-based temporal fusion approach for surgical triplet recognition, Int. J. Comput. Assist. Radiol. Surg. 18 (6) (2023) 1053--1059. \url{https://doi.org/10.1007/s11548-023-02914-1}.
\bibitem{ref23}
C.I. Nwoye, T. Yu, S. Sharma, A. Murali, D. Alapatt, A. Vardazaryan, K. Yuan, J. Hajek, W. Reiter, A. Yamlahi, F.-H. Smidt, X. Zou, G. Zheng, B. Oliveira, H.R. Torres, S. Kondo, S. Kasai, F. Holm, E. Özsoy, S. Gui, H. Li, S. Raviteja, R. Sathish, P. Poudel, B. Bhattarai, Z. Wang, G. Rui, M. Schellenberg, J.L. Vilaça, T. Czempiel, Z. Wang, D. Sheet, S.K. Thapa, M. Berniker, P. Godau, P. Morais, S. Regmi, T.N. Tran, J. Fonseca, J.-H. Nölke, E. Lima, E. Vazquez, L. Maier-Hein, N. Navab, P. Mascagni, B. Seeliger, C. Gonzalez, D. Mutter, N. Padoy, CholecTriplet2022: Show me a tool and tell me the triplet --- An endoscopic vision challenge for surgical action triplet detection, Med. Image Anal. 89 (2023) 102888. \url{https://doi.org/10.1016/j.media.2023.102888}.
\bibitem{ref24}
J. Pei, J. Zhang, G. Qin, K. Wang, Y. Jin, P.-A. Heng, Instrument-Tissue-Guided Surgical Action Triplet Detection via Textual-Temporal Trail Exploration, IEEE Trans. Med. Imaging 44 (12) (2025) 5278--5289. \url{https://doi.org/10.1109/tmi.2025.3590457}.
\bibitem{ref25}
S. Sharma, C.I. Nwoye, D. Mutter, N. Padoy, Surgical Action Triplet Detection by Mixed Supervised Learning of Instrument-Tissue Interactions, Medical Image Computing and Computer Assisted Intervention -- MICCAI 2023 14228 (2023) 505--514. \url{https://doi.org/10.1007/978-3-031-43996-4_48}.
\bibitem{ref26}
D. Meng, X. Chen, Z. Fan, G. Zeng, H. Li, Y. Yuan, L. Sun, J. Wang, Conditional DETR for Fast Training Convergence, 2021 IEEE/CVF International Conference on Computer Vision (ICCV) (2021) 3631--3640. \url{https://doi.org/10.1109/iccv48922.2021.00363}.
\bibitem{ref27}
P. Gao, M. Zheng, X. Wang, J. Dai, H. Li, Fast Convergence of DETR with Spatially Modulated Co-Attention, 2021 IEEE/CVF International Conference on Computer Vision (ICCV) (2021) 3601--3610. \url{https://doi.org/10.1109/iccv48922.2021.00360}.
\bibitem{ref28}
X. Zhu, W. Su, L. Lu, B. Li, X. Wang, J. Dai, Deformable DETR: Deformable Transformers for End-to-End Object Detection, International Conference on Learning Representations (ICLR) (2021). \url{https://openreview.net/forum?id=gZ9hCDWe6ke}.
\bibitem{ref29}
N. Carion, F. Massa, G. Synnaeve, N. Usunier, A. Kirillov, S. Zagoruyko, End-to-End Object Detection with Transformers, Computer Vision -- ECCV 2020 12346 (2020) 213--229. \url{https://doi.org/10.1007/978-3-030-58452-8_13}.
\bibitem{ref30}
K. He, X. Zhang, S. Ren, J. Sun, Deep Residual Learning for Image Recognition, 2016 IEEE Conference on Computer Vision and Pattern Recognition (CVPR) (2016) 770--778. \url{https://doi.org/10.1109/cvpr.2016.90}.
% Balance only the final bibliography page; all figures have already appeared.
\balance
\bibitem{ref31}
R. Xiong, Y. Yang, D. He, K. Zheng, S. Zheng, C. Xing, H. Zhang, Y. Lan, L. Wang, T. Liu, On Layer Normalization in the Transformer Architecture, Proceedings of the 37th International Conference on Machine Learning 119 (2020) 10524--10533. \url{https://proceedings.mlr.press/v119/xiong20b.html}.
\bibitem{ref32}
A. Vaswani, N. Shazeer, N. Parmar, J. Uszkoreit, L. Jones, A.N. Gomez, \L{}. Kaiser, I. Polosukhin, Attention Is All You Need, Advances in Neural Information Processing Systems 30 (2017) 5998--6008. \url{https://papers.nips.cc/paper_files/paper/2017/hash/3f5ee243547dee91fbd053c1c4a845aa-Abstract.html}.
\bibitem{ref33}
A. Kirillov, Y. Wu, K. He, R. Girshick, PointRend: Image Segmentation As Rendering, 2020 IEEE/CVF Conference on Computer Vision and Pattern Recognition (CVPR) (2020) 9796--9805. \url{https://doi.org/10.1109/cvpr42600.2020.00982}.
\bibitem{ref34}
O. Russakovsky, J. Deng, H. Su, J. Krause, S. Satheesh, S. Ma, Z. Huang, A. Karpathy, A. Khosla, M. Bernstein, A.C. Berg, L. Fei-Fei, ImageNet Large Scale Visual Recognition Challenge, Int. J. Comput. Vis. 115 (3) (2015) 211--252. \url{https://doi.org/10.1007/s11263-015-0816-y}.
\bibitem{ref35}
I. Loshchilov, F. Hutter, Decoupled Weight Decay Regularization, International Conference on Learning Representations (ICLR) (2019). \url{https://openreview.net/forum?id=Bkg6RiCqY7}.
\bibitem{ref36}
I. Loshchilov, F. Hutter, SGDR: Stochastic Gradient Descent with Warm Restarts, International Conference on Learning Representations (ICLR) (2017). \url{https://openreview.net/forum?id=Skq89Scxx}.
\bibitem{ref37}
P. Micikevicius, S. Narang, J. Alben, G. Diamos, E.K. Elsen, D. Garcia, B. Ginsburg, M. Houston, O. Kuchaiev, G. Venkatesh, H. Wu, Mixed Precision Training, International Conference on Learning Representations (ICLR) (2018). \url{https://iclr.cc/virtual/2018/poster/288}.
\bibitem{ref38}
A. Paszke, S. Gross, F. Massa, A. Lerer, J. Bradbury, G. Chanan, T. Killeen, Z. Lin, N. Gimelshein, L. Antiga, A. Desmaison, A. Kopf, E. Yang, Z. DeVito, M. Raison, A. Tejani, S. Chilamkurthy, B. Steiner, L. Fang, J. Bai, S. Chintala, PyTorch: An Imperative Style, High-Performance Deep Learning Library, Advances in Neural Information Processing Systems 32 (2019) 8026--8037. \url{https://proceedings.neurips.cc/paper_files/paper/2019/hash/bdbca288fee7f92f2bfa9f7012727740-Abstract.html}.
\bibitem{ref39}
T. Wolf, L. Debut, V. Sanh, J. Chaumond, C. Delangue, A. Moi, P. Cistac, T. Rault, R. Louf, M. Funtowicz, J. Davison, S. Shleifer, P. von Platen, C. Ma, Y. Jernite, J. Plu, C. Xu, T. Le Scao, S. Gugger, M. Drame, Q. Lhoest, A. Rush, Transformers: State-of-the-Art Natural Language Processing, Proceedings of the 2020 Conference on Empirical Methods in Natural Language Processing: System Demonstrations (2020) 38--45. \url{https://doi.org/10.18653/v1/2020.emnlp-demos.6}.
\bibitem{ref40}
T.-Y. Lin, M. Maire, S. Belongie, J. Hays, P. Perona, D. Ramanan, P. Dollár, C.L. Zitnick, Microsoft COCO: Common Objects in Context, Computer Vision -- ECCV 2014 8693 (2014) 740--755. \url{https://doi.org/10.1007/978-3-319-10602-1_48}.
\end{thebibliography}
\end{document}